\documentclass[11pt]{article}

\usepackage{booktabs}
\usepackage{graphicx}
\usepackage{xcolor}
\usepackage{colortbl}
\definecolor{gaingreen}{HTML}{1A7F37}
\definecolor{dropred}{HTML}{C62828}
\newcommand{\dgain}[1]{{\scriptsize\textcolor{gaingreen}{$#1$}}}
\newcommand{\ddrop}[1]{{\scriptsize\textcolor{dropred}{$#1$}}}

\usepackage[preprint]{acl}

\usepackage{times}
\usepackage{latexsym}

\usepackage[T1]{fontenc}

\usepackage[utf8]{inputenc}

\usepackage{microtype}

\usepackage{inconsolata}

\usepackage{graphicx}

\title{Shifted in Training, Recovered at Inference: Recentering Thinking Models in Privileged On-Policy Self-Distillation}

\author{
  \textbf{Ruijie Wang\textsuperscript{1,2}},
  \textbf{Bowen Fan\textsuperscript{1}},
  \textbf{Tarcisio Mendes de Farias\textsuperscript{2}},
\\
  \textbf{Ana-Claudia Sima\textsuperscript{2}},
  \textbf{Michael Krauthammer\textsuperscript{1}}
\\
\\
  \textsuperscript{1}University of Zurich,
  \textsuperscript{2}SIB Swiss Institute of Bioinformatics
\\
  \small{
    \textbf{Correspondence:} \href{mailto:ruijie.wang@uzh.ch}{ruijie.wang@uzh.ch}
  }
}

\begin{document}
\maketitle

\begin{abstract}

On-policy self-distillation (OPSD) has recently emerged as a popular post-training method for large language models (LLMs).
However, when applied directly to thinking models with long chain-of-thought reasoning, it exhibits several critical issues, particularly performance degradation, reference hallucination, and suppressed reconsideration.
We identify an \emph{activation offset} in the OPSD-trained student whose removal mitigates these issues, and show how to measure it: when the student and its original base model are run on a small set of shared \emph{prefixes}, each consisting of a held-out question followed by a pre-written answer, their averaged residual streams over a fixed token span differ mainly by one common offset vector per layer that is independent of the question.
We propose \emph{recentering}, a simple training-free correction that subtracts this offset at inference, which effectively reverses the performance degradation and curbs reference hallucination and suppressed reconsideration.
In experiments on Qwen3 (1.7B, 4B, 8B) and OLMo~3 (7B), recentering recovered the accuracy lost at the full generation budget and retained 58\% to 95\% of OPSD's accuracy gain at a short budget.
Also, on the Qwen3 models, it reduced reference hallucination by 56\% to 75\% and restored 35\% to 63\% of the suppressed reconsideration.

\end{abstract}

\begin{figure}[t]
  \centering
  \includegraphics[width=\columnwidth]{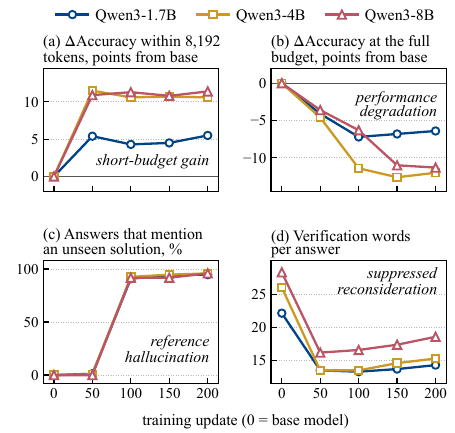}
  \caption{Qwen3-1.7B, -4B, and -8B models show short-budget gain (a) and three known issues (b--d) in OPSD training: full-budget performance degradation, reference hallucination, and suppressed reconsideration.
  The y-axis of (a) and (b) is the student's accuracy minus the base model's, in percentage points. (a) counts only the answers that are correct and finish within 8,192 tokens; (b)--(d) use the full budget of 38,912 tokens.}
  \label{fig:training}
\end{figure}

\begin{figure*}[t]
  \centering
  \includegraphics[width=\textwidth]{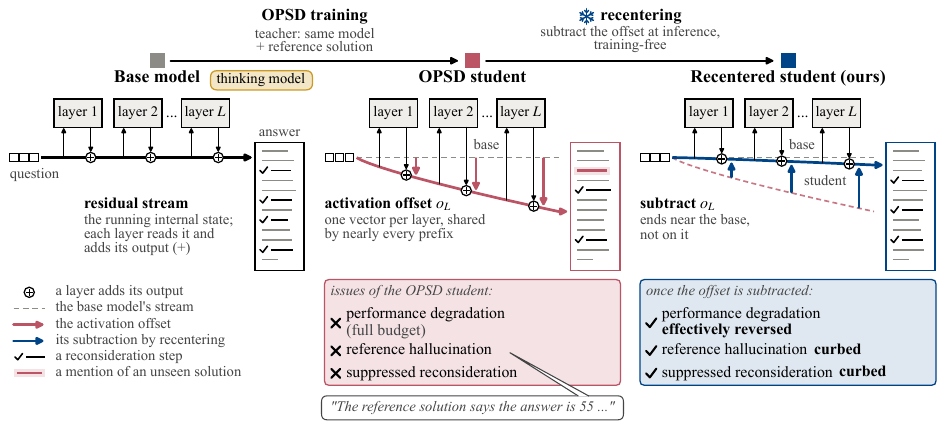}
  \caption{A schematic overview of the \emph{activation offset} $o_L$, which we identify by comparing the residual stream of an OPSD-trained student with that of its original base model while both models process the same prefixes (questions followed by pre-written answers) token by token.
  For a given student, the offset is nearly constant across questions, and removing it mitigates the three major issues of OPSD-trained thinking models.
  Based on this finding, we propose \emph{recentering}, a training-free method that subtracts the offset at inference, which effectively reverses the first issue and curbs the other two.}
  \label{fig:overview}
\end{figure*}

\section{Introduction}
\label{sec:intro}

Recently, privileged on-policy self-distillation \citep[OPSD;][]{DBLP:journals/corr/abs-2601-18734} has emerged as a promising method for post-training large language models (LLMs) on reasoning tasks \citep{DBLP:journals/corr/abs-2603-24472,DBLP:journals/corr/abs-2607-05184,DBLP:journals/corr/abs-2607-02234}.
The core idea of OPSD is to supervise a student model with a teacher model that is a copy of the student itself but additionally receives privileged information for each training question, such as the reference solution.
The teacher can therefore provide hindsight feedback to the student.
Compared to reinforcement learning with verifiable rewards (RLVR) \citep[e.g.,][]{DBLP:journals/corr/abs-2402-03300}, OPSD provides dense supervision at the token level.
Moreover, unlike conventional on-policy distillation (OPD) \citep{DBLP:conf/iclr/AgarwalVZSGGB24}, it requires no external teacher \citep{DBLP:journals/corr/abs-2601-18734,DBLP:journals/corr/abs-2601-20802}.
Promising results have been reported in mathematical reasoning \citep{DBLP:journals/corr/abs-2601-18734}, scientific reasoning \citep{DBLP:journals/corr/abs-2601-20802,DBLP:journals/corr/abs-2605-11613}, as well as tool use and competitive programming \citep{DBLP:journals/corr/abs-2601-20802}.

However, these results come mainly from models without a thinking mode or whose thinking mode is disabled during training \citep{DBLP:journals/corr/abs-2601-18734,DBLP:journals/corr/abs-2601-20802,DBLP:journals/corr/abs-2605-11613}.
When OPSD is applied directly to \emph{thinking models with long chain-of-thought reasoning}, three critical issues emerge:
\emph{performance degradation}, where the student often falls below its base model \citep{DBLP:journals/corr/abs-2609-39118,DBLP:journals/corr/abs-2609-20612}, most clearly at long generation budgets \citep{DBLP:journals/corr/abs-2607-05184};
\emph{reference hallucination} \citep{DBLP:journals/corr/abs-2610-34005}, where the student mentions a hallucinated reference solution that was never provided, identified in this paper by an LLM judge;
and \emph{suppressed reconsideration} \citep{DBLP:journals/corr/abs-2607-05184,DBLP:journals/corr/abs-2609-20612}, where the student verifies and reconsiders its reasoning less, often measured by the verification words per answer.
Figure~\ref{fig:training} shows these issues in our own Qwen3-1.7B, -4B and -8B students, trained with thinking enabled on OpenThoughts-Math-30K \citep{DBLP:conf/iclr/GuhaMKRSBNMVSSF26,DBLP:journals/corr/abs-2601-18734} with 32 questions per update, and evaluated on 120 competition-math problems from AIME 2024--2026 and HMMT February 2025 \citep{DBLP:conf/nips/BalunovicDPJV25}.
Regarding these issues, recent work has mainly analyzed the teacher's supervision signal \citep{DBLP:journals/corr/abs-2607-05184,DBLP:journals/corr/abs-2608-04794,DBLP:journals/corr/abs-2609-39118,DBLP:journals/corr/abs-2609-20612} and proposed mitigations that adjust this signal at the token level during training \citep{DBLP:journals/corr/abs-2607-02234,DBLP:journals/corr/abs-2607-10805,DBLP:journals/corr/abs-2610-34005}.
However, what changes inside the student model, and how this change relates to its shift in behavior and performance, remains unexplored for students trained with thinking enabled.

We address this gap by comparing the residual streams of OPSD students with those of their base models (Figure~\ref{fig:overview}).
When a student and its base model process the same \emph{prefixes}, each consisting of a held-out question followed by an answer written in advance by a base model, their residual streams differ mainly by one mean vector per layer, which we call the student's \emph{activation offset} (Figure~\ref{fig:overview}, middle).
Note that the answers in the prefixes may come from different models in the same family: the 4B base model served all the three sizes of the Qwen3 models in our experiments.
The same prefixes are given as input to both the student and its base model, so the difference reflects the models and not the text that they process.
Furthermore, the offset has three notable properties:
for a given student, nearly every prefix is shifted along it;
separate training runs of the same setting exhibit nearly the same offset; 
and it grows with depth, being largest in the upper layers.
We observe the offset in LoRA-trained students of Qwen3 (1.7B, 4B, 8B) and OLMo~3 (7B), and in Qwen3-4B and OLMo~3 students trained with all parameters.
This finding suggests a simple, training-free correction, which we call \emph{recentering} (Figure~\ref{fig:overview}, right): given an OPSD-trained student, we measure its offset once on a small set of prefixes and subtract it from the student's residual stream at inference on new questions.

We evaluate recentering on the four thinking models, i.e., Qwen3 (1.7B, 4B, 8B) and OLMo~3 (7B), on competition-level math questions.
Our experiments demonstrate that recentering effectively reverses the performance degradation and curbs reference hallucination and suppressed reconsideration.
At the full budget, it recovers the accuracy that OPSD loses, and at the short budget the recentered students retain 58\% to 95\% of OPSD's gain.
On the Qwen3 students, it reduces reference hallucination by 56\% to 75\% and restores 35\% to 63\% of the suppressed reconsideration.
Beyond these results, we verify the properties of the offset, examine alternative ways to compute and to subtract it, and compare recentering with recent training-based mitigation methods.

Our contributions are as follows.
\begin{itemize}
  \item We show that an OPSD-trained thinking model is shifted from its base model by an activation offset that is largely independent of the input question.
  To our knowledge, this is the first work to identify this offset for the models trained with thinking enabled and to show that removing it mitigates the issues of OPSD.
  \item We propose \emph{recentering}, a training-free method that measures this offset once and subtracts it at inference. Our results show that recentering effectively mitigates the three issues of OPSD students regarding performance degradation, reference hallucination, and suppressed reconsideration.
  It is highly competitive even compared with recent training-based methods.
  \item We conduct an extensive evaluation and analysis on thinking models of several sizes, covering the properties of the offset and alternative ways to compute and subtract it, and providing findings for future work.
\end{itemize}
\section{Related Work}
\label{sec:related}

\paragraph{On-policy self-distillation.}
Self-Distillation Policy Optimization \citep[SDPO;][]{DBLP:journals/corr/abs-2601-20802} and Self-Distillation Fine-Tuning \citep[SDFT;][]{DBLP:journals/corr/abs-2601-19897} are closely related methods that condition the teacher on environment feedback and demonstrations, respectively, instead of reference solutions.
Subsequent variants of OPSD modify the teacher's privileged information \citep{DBLP:journals/corr/abs-2610-05048,DBLP:journals/corr/abs-2608-01589,DBLP:journals/corr/abs-2609-32667} or its token-level signal, either directly \citep{DBLP:journals/corr/abs-2606-11709,DBLP:journals/corr/abs-2607-10805,DBLP:journals/corr/abs-2607-02234} or by steering the teacher's activations \citep{DBLP:journals/corr/abs-2609-38342,DBLP:journals/corr/abs-2610-34005}, for more effective supervision and further performance gains.
All of these variants intervene on the teacher's side during training, whereas recentering leaves the training unchanged and acts on the already trained student at inference, providing a lightweight correction that requires only forward passes over a small set of prefixes.

\paragraph{OPSD on thinking models.}
The issues that arise with OPSD on thinking models have been reported as common and challenging \citep{DBLP:journals/corr/abs-2608-04794,DBLP:journals/corr/abs-2607-10805,DBLP:journals/corr/abs-2609-20612}.
Among recent analyses, performance degradation was found to intensify as the training rollouts grow longer \citep{DBLP:journals/corr/abs-2609-39118}, and suppressed reconsideration was linked to the penalty on reconsideration tokens during OPSD training \citep{DBLP:journals/corr/abs-2607-05184}.
Reference hallucination \citep{DBLP:journals/corr/abs-2610-34005} was also reported as privileged information leakage for an instruction-tuned model \citep{DBLP:journals/corr/abs-2604-03128}.
However, none of these studies examines the shift of the trained student from its base model in activation space.

\paragraph{Activation shifts and steering.}
The internal activations of LLMs have been used as a tool to monitor and manipulate model behaviors \citep{DBLP:journals/corr/abs-2310-01405,DBLP:journals/corr/abs-2507-21509}.
For a target behavior, steering methods construct a vector from contrasting examples and add it to the residual stream at inference \citep{DBLP:conf/acl/RimskyGSTHT24,DBLP:journals/corr/abs-2506-18167}.
Related studies also use the mean activation difference from the base model in controlled experiments to inspect how a pre-defined property, often one carried by curated training data, is learned \citep{DBLP:conf/iclr/MinderDSCHWN26,DBLP:journals/corr/abs-2606-00995,DBLP:journals/corr/abs-2605-28467}.
For example, \citet{DBLP:journals/corr/abs-2609-28682} use this difference to audit how much of the gain from post-training with thinking disabled comes from a shift toward the thinking mode.
In contrast, our activation offset is not tied to any pre-defined behavior or property, and our training data are not curated to instill one.
Changes in behavior enter only as a collective outcome of removing the offset.

\section{Method: Recentering}
\label{sec:method}

\begin{figure}[t]
  \centering
  \includegraphics[width=\columnwidth]{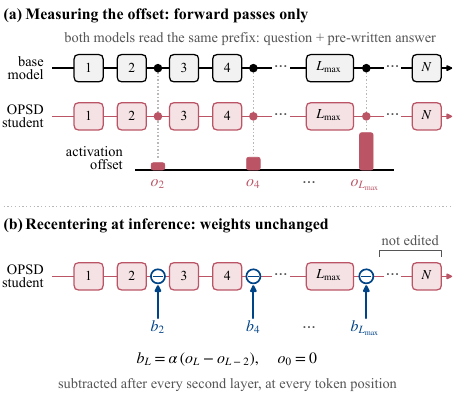}
  \caption{Recentering. Boxes are transformer layers, and the line is the residual stream. (a) The base model and the student are run on the same prefixes. Bars show the offset $o_L$ (Eq.~\ref{eq:offset}) after every second layer (heights are only for illustration).
  (b) At inference, a bias $b_L$ (Eq.~\ref{eq:bias}) is subtracted after each of these layers, at every token position.}
  \label{fig:method}
\end{figure}

Recentering has two steps (Figure~\ref{fig:method}): we measure the activation offset of an OPSD-trained student from its base model once, and we subtract it from the student's residual stream at inference.
Neither step involves training, and the student's weights remain unchanged.

\subsection{Measuring the Activation Offset}
\label{sec:method-offset}

We consider students trained with standard OPSD \citep{DBLP:journals/corr/abs-2601-18734}:
The teacher is a frozen copy of the student's base model.
The teacher's prompt contains reference solutions after input questions.
The student sees only the input questions and is trained to match the teacher's next-token distributions on answers that it samples itself.
Note that we keep the thinking mode, i.e., long chain-of-thought reasoning, enabled for both the student and teacher during training.
Our recentering is applied after the OPSD training has finished.
We only require the base model and the trained student without any further training.

Specifically, we denote the base model as $\mathrm{B}$ and the OPSD-trained student as $\mathrm{S}$.
Both models consist of $N$ transformer layers.
For a model $M \in \{\mathrm{B}, \mathrm{S}\}$, when given an input token sequence $x$, we denote its residual stream at layer $L$ and position $j$ as $h^{M}_{L}(x,j)$.
Note that $h^{M}_{L}(x,j)$ is the output of layer $L$ including its skip connection, i.e., the residual stream of layer $L-1$ plus the update of layer $L$.
The offset is measured on a set $\mathcal{P}$ of \emph{prefixes}: each prefix $x$ consists of the student's prompt for a held-out question, without a reference solution, followed by an answer that a base model of the same family has written in advance.
Both models read the same tokens of each prefix, and no new text is generated.
We average the difference between their residual streams over the positions $\mathcal{T}_{x}$ of a fixed window of answer tokens, counted from the first token of the answer:
\begin{equation}
  \delta_{L}(x) = \frac{1}{|\mathcal{T}_{x}|} \sum_{j \in \mathcal{T}_{x}} \bigl( h^{\mathrm{S}}_{L}(x,j) - h^{\mathrm{B}}_{L}(x,j) \bigr).
  \label{eq:delta}
\end{equation}
The \emph{activation offset} of the student at layer $L$ is the mean of these differences over all prefixes:
\begin{equation}
  o_{L} = \frac{1}{|\mathcal{P}|} \sum_{x \in \mathcal{P}} \delta_{L}(x).
  \label{eq:offset}
\end{equation}
Section~\ref{sec:offset-props} shows that the $\delta_{L}(x)$ of different prefixes point nearly the same way.
Their mean is an inherent characteristic of the student (i.e., the OPSD-trained model) and not of an individual prefix.

\subsection{Recentering at Inference}
\label{sec:method-recenter}
At inference, recentering subtracts a bias $b_{L}$ from the residual stream of the student after every second layer, $L \in \mathcal{L} = \{2, 4, \dots, L_{\max}\}$ with $L_{\max} < N$.
Since a bias subtracted after layer $L$ stays removed at all higher layers, $b_{L}$ only has to cover the part of the offset that arises between layers $L-2$ and $L$.
The biases are the same for every input and are subtracted at every position of the prompt and of the generated text, not only in the window on which the offset is measured.
\begin{equation}
  b_{L} = \alpha\,\bigl(o_{L} - o_{L-2}\bigr) \quad \mbox{for } L \in \mathcal{L},
  \label{eq:bias}
\end{equation}
with the convention $o_{0} = 0$.
The strength $\alpha$ scales the edit, and we set $\alpha = 1$ unless stated otherwise.

\subsection{More Fine-grained Offset: a Layer-by-layer Estimate}
\label{sec:fine-grained-estimate}
We call the method in Section~\ref{sec:method-offset} the \emph{one-pass estimate}, as it needs only one forward pass of each model for each given prefix (Eq.~\ref{eq:delta}).
However, each offset is measured on the student without any layers subtracting the biases of Eq.~\ref{eq:bias}.
At inference, after the lower layers are recentered, the offset that remains at a higher layer may differ from the one that Eq.~\ref{eq:bias} assumes.
Therefore, we also propose the \emph{layer-by-layer estimate}, which computes the biases in the order $L = 2, 4, \dots, L_{\max}$ and measures each $b_{L}$ on the student $\mathrm{S}_{<L}$, from which the biases $b_{2}, \dots, b_{L-2}$ are already subtracted ($\mathrm{S}_{<2} = \mathrm{S}$):
\begin{equation}
  b_{L} = \frac{\alpha}{n} \sum_{x \in \mathcal{P}} \sum_{j \in \mathcal{T}_{x}} \bigl( h^{\mathrm{S}_{<L}}_{L}(x,j) - h^{\mathrm{B}}_{L}(x,j) \bigr),
  \label{eq:bias-lbl}
\end{equation}
where $n = \sum_{x \in \mathcal{P}} |\mathcal{T}_{x}|$, and we set $\alpha = 1$.
For each given prefix, it requires one forward pass of $\mathrm{B}$ and, for each $L \in \mathcal{L}$, one forward pass of $\mathrm{S}_{<L}$ up to layer $L$.

\section{Experiments}
\label{sec:experiments}

\begin{table*}[t]
\centering
\small
\begin{tabular}{@{}l cccc r@{}l cccc r@{}l@{}}
\toprule
  & \multicolumn{6}{c}{Full budget (38,912 tokens)} & \multicolumn{6}{c@{}}{Short budget (8,192 tokens)} \\
\cmidrule(lr){2-7}\cmidrule(l){8-13}
 & \multicolumn{3}{c}{AIME} & \makebox[0pt]{HMMT} & \multicolumn{2}{c}{All 120 questions} & \multicolumn{3}{c}{AIME} & \makebox[0pt]{HMMT} & \multicolumn{2}{c@{}}{All 120 questions} \\
\cmidrule(lr){2-4}\cmidrule{5-5}\cmidrule(lr){6-7}\cmidrule(lr){8-10}\cmidrule{11-11}\cmidrule(l){12-13}
Model & \makebox[0pt]{2024} & \makebox[0pt]{2025} & \makebox[0pt]{2026} & \makebox[0pt]{2025} & Acc. & \multicolumn{1}{l}{\ $\Delta$Acc.} & \makebox[0pt]{2024} & \makebox[0pt]{2025} & \makebox[0pt]{2026} & \makebox[0pt]{2025} & Acc. & \multicolumn{1}{l@{}}{\ $\Delta$Acc.} \\
\midrule
\multicolumn{13}{@{}l}{\emph{LoRA adapter}} \\
Qwen3-1.7B & 46.5 & 35.0 & \textbf{39.6} & 23.3 & 36.1 &  & 15.8 & 16.4 & 12.2 & \phantom{0}9.0 & 13.4 &  \\
OPSD student & 40.6 & 31.8 & 32.9 & 20.3 & 31.4 &  & \textbf{21.4} & 18.9 & \textbf{22.1} & \phantom{0}8.3 & \textbf{17.7} &  \\
+ Recentering & \textbf{52.4} & \textbf{37.4} & 38.3 & \textbf{25.6} & \textbf{38.4} & \begin{picture}(44.7,0){\color{dropred}\qbezier[120](1.5,22)(6.5,18)(1.5,14)}\put(5.0,18){\makebox(0,0)[l]{\ddrop{-4.7}}}{\color{gaingreen}\qbezier[120](1.5,12)(6.5,8)(1.5,4)}\put(5.0,8){\makebox(0,0)[l]{\dgain{+7.0}}}{\color{gaingreen}\qbezier[240](22.6,21)(31.6,13)(22.6,5)}\put(28.1,13){\makebox(0,0)[l]{\dgain{+2.3}}}\end{picture} & 20.3 & \textbf{21.5} & 18.8 & \phantom{0}\textbf{9.6} & 17.5 & \begin{picture}(48.6,0){\color{gaingreen}\qbezier[120](1.5,22)(6.5,18)(1.5,14)}\put(5.0,18){\makebox(0,0)[l]{\dgain{+4.3}}}{\color{dropred}\qbezier[120](1.5,12)(6.5,8)(1.5,4)}\put(5.0,8){\makebox(0,0)[l]{\ddrop{-0.2}}}{\color{gaingreen}\qbezier[240](26.5,21)(35.5,13)(26.5,5)}\put(32.0,13){\makebox(0,0)[l]{\dgain{+4.1}}}\end{picture} \\
\addlinespace
Qwen3-4B & \textbf{74.2} & 64.3 & 66.1 & \textbf{43.3} & 62.0 &  & 25.8 & 18.2 & 17.5 & \phantom{0}8.5 & 17.5 &  \\
OPSD student & 70.6 & 63.1 & 61.0 & 41.8 & 59.1 &  & 34.3 & \textbf{30.4} & \textbf{35.1} & \textbf{12.6} & \textbf{28.1} &  \\
+ Recentering & 74.0 & \textbf{68.1} & \textbf{67.6} & 42.8 & \textbf{63.1} & \begin{picture}(44.7,0){\color{dropred}\qbezier[120](1.5,22)(6.5,18)(1.5,14)}\put(5.0,18){\makebox(0,0)[l]{\ddrop{-2.9}}}{\color{gaingreen}\qbezier[120](1.5,12)(6.5,8)(1.5,4)}\put(5.0,8){\makebox(0,0)[l]{\dgain{+4.0}}}{\color{gaingreen}\qbezier[240](22.6,21)(31.6,13)(22.6,5)}\put(28.1,13){\makebox(0,0)[l]{\dgain{+1.1}}}\end{picture} & \textbf{34.6} & 26.8 & 32.8 & 11.9 & 26.5 & \begin{picture}(48.6,0){\color{gaingreen}\qbezier[120](1.5,22)(6.5,18)(1.5,14)}\put(5.0,18){\makebox(0,0)[l]{\dgain{+10.6}}}{\color{dropred}\qbezier[120](1.5,12)(6.5,8)(1.5,4)}\put(5.0,8){\makebox(0,0)[l]{\ddrop{-1.6}}}{\color{gaingreen}\qbezier[240](26.5,21)(35.5,13)(26.5,5)}\put(32.0,13){\makebox(0,0)[l]{\dgain{+9.0}}}\end{picture} \\
\addlinespace
Qwen3-8B & 76.3 & \textbf{69.6} & 66.1 & 44.7 & 64.2 &  & 22.8 & 16.8 & 17.4 & \phantom{0}8.1 & 16.3 &  \\
OPSD student & 72.2 & 66.0 & 65.6 & 40.1 & 61.0 &  & \textbf{37.9} & \textbf{28.9} & \textbf{31.9} & \textbf{11.8} & \textbf{27.6} &  \\
+ Recentering & \textbf{76.4} & 69.2 & \textbf{67.6} & \textbf{45.0} & \textbf{64.5} & \begin{picture}(44.7,0){\color{dropred}\qbezier[120](1.5,22)(6.5,18)(1.5,14)}\put(5.0,18){\makebox(0,0)[l]{\ddrop{-3.2}}}{\color{gaingreen}\qbezier[120](1.5,12)(6.5,8)(1.5,4)}\put(5.0,8){\makebox(0,0)[l]{\dgain{+3.5}}}{\color{gaingreen}\qbezier[240](22.6,21)(31.6,13)(22.6,5)}\put(28.1,13){\makebox(0,0)[l]{\dgain{+0.3}}}\end{picture} & 34.2 & 25.4 & 31.1 & 10.4 & 25.3 & \begin{picture}(48.6,0){\color{gaingreen}\qbezier[120](1.5,22)(6.5,18)(1.5,14)}\put(5.0,18){\makebox(0,0)[l]{\dgain{+11.3}}}{\color{dropred}\qbezier[120](1.5,12)(6.5,8)(1.5,4)}\put(5.0,8){\makebox(0,0)[l]{\ddrop{-2.3}}}{\color{gaingreen}\qbezier[240](26.5,21)(35.5,13)(26.5,5)}\put(32.0,13){\makebox(0,0)[l]{\dgain{+9.0}}}\end{picture} \\
\addlinespace
OLMo 3 (7B) & 72.8 & \textbf{65.7} & \textbf{69.6} & 45.1 & 63.3 &  & 18.1 & 17.2 & 12.6 & \phantom{0}8.2 & 14.0 &  \\
OPSD student & 72.5 & 64.9 & 69.2 & 42.5 & 62.3 &  & \textbf{24.3} & \textbf{17.4} & \textbf{17.4} & \phantom{0}8.6 & \textbf{16.9} &  \\
+ Recentering & \textbf{73.5} & 65.6 & 69.3 & \textbf{45.7} & \textbf{63.5} & \begin{picture}(44.7,0){\color{dropred}\qbezier[120](1.5,22)(6.5,18)(1.5,14)}\put(5.0,18){\makebox(0,0)[l]{\ddrop{-1.0}}}{\color{gaingreen}\qbezier[120](1.5,12)(6.5,8)(1.5,4)}\put(5.0,8){\makebox(0,0)[l]{\dgain{+1.2}}}{\color{gaingreen}\qbezier[240](22.6,21)(31.6,13)(22.6,5)}\put(28.1,13){\makebox(0,0)[l]{\dgain{+0.2}}}\end{picture} & 21.5 & 17.1 & 15.4 & \phantom{0}\textbf{9.9} & 16.0 & \begin{picture}(48.6,0){\color{gaingreen}\qbezier[120](1.5,22)(6.5,18)(1.5,14)}\put(5.0,18){\makebox(0,0)[l]{\dgain{+2.9}}}{\color{dropred}\qbezier[120](1.5,12)(6.5,8)(1.5,4)}\put(5.0,8){\makebox(0,0)[l]{\ddrop{-0.9}}}{\color{gaingreen}\qbezier[240](26.5,21)(35.5,13)(26.5,5)}\put(32.0,13){\makebox(0,0)[l]{\dgain{+2.0}}}\end{picture} \\
\midrule
\multicolumn{13}{@{}l}{\emph{All parameters trained}} \\
Qwen3-4B & 74.2 & 64.3 & 66.1 & 43.3 & 62.0 &  & 25.8 & 18.2 & 17.5 & \phantom{0}8.5 & 17.5 &  \\
OPSD student & 72.9 & 64.7 & \textbf{66.2} & \textbf{46.2} & 62.5 &  & \textbf{35.1} & \textbf{27.6} & \textbf{31.1} & \textbf{12.2} & \textbf{26.5} &  \\
+ Recentering & \textbf{74.6} & \textbf{67.2} & 64.3 & 45.1 & \textbf{62.8} & \begin{picture}(44.7,0){\color{gaingreen}\qbezier[120](1.5,22)(6.5,18)(1.5,14)}\put(5.0,18){\makebox(0,0)[l]{\dgain{+0.5}}}{\color{gaingreen}\qbezier[120](1.5,12)(6.5,8)(1.5,4)}\put(5.0,8){\makebox(0,0)[l]{\dgain{+0.3}}}{\color{gaingreen}\qbezier[240](22.6,21)(31.6,13)(22.6,5)}\put(28.1,13){\makebox(0,0)[l]{\dgain{+0.8}}}\end{picture} & 34.4 & 22.4 & 26.0 & 11.2 & 23.5 & \begin{picture}(48.6,0){\color{gaingreen}\qbezier[120](1.5,22)(6.5,18)(1.5,14)}\put(5.0,18){\makebox(0,0)[l]{\dgain{+9.0}}}{\color{dropred}\qbezier[120](1.5,12)(6.5,8)(1.5,4)}\put(5.0,8){\makebox(0,0)[l]{\ddrop{-3.0}}}{\color{gaingreen}\qbezier[240](26.5,21)(35.5,13)(26.5,5)}\put(32.0,13){\makebox(0,0)[l]{\dgain{+6.0}}}\end{picture} \\
\addlinespace
OLMo 3 (7B) & \textbf{72.8} & 65.7 & 69.6 & 45.1 & 63.3 &  & 18.1 & \textbf{17.2} & 12.6 & \phantom{0}8.2 & 14.0 &  \\
OPSD student & 71.8 & 65.4 & 67.1 & \textbf{45.8} & 62.5 &  & \textbf{22.4} & 16.5 & \textbf{16.0} & \phantom{0}\textbf{8.9} & \textbf{15.9} &  \\
+ Recentering & 72.5 & \textbf{67.5} & \textbf{71.8} & 45.0 & \textbf{64.2} & \begin{picture}(44.7,0){\color{dropred}\qbezier[120](1.5,22)(6.5,18)(1.5,14)}\put(5.0,18){\makebox(0,0)[l]{\ddrop{-0.8}}}{\color{gaingreen}\qbezier[120](1.5,12)(6.5,8)(1.5,4)}\put(5.0,8){\makebox(0,0)[l]{\dgain{+1.7}}}{\color{gaingreen}\qbezier[240](22.6,21)(31.6,13)(22.6,5)}\put(28.1,13){\makebox(0,0)[l]{\dgain{+0.9}}}\end{picture} & 20.3 & 16.8 & 14.4 & \phantom{0}\textbf{8.9} & 15.1 & \begin{picture}(48.6,0){\color{gaingreen}\qbezier[120](1.5,22)(6.5,18)(1.5,14)}\put(5.0,18){\makebox(0,0)[l]{\dgain{+1.9}}}{\color{dropred}\qbezier[120](1.5,12)(6.5,8)(1.5,4)}\put(5.0,8){\makebox(0,0)[l]{\ddrop{-0.8}}}{\color{gaingreen}\qbezier[240](26.5,21)(35.5,13)(26.5,5)}\put(32.0,13){\makebox(0,0)[l]{\dgain{+1.1}}}\end{picture} \\
\bottomrule
\end{tabular}
\caption{Accuracy (\%) by benchmark and on all 120 questions for each base model, its OPSD student, and the same student with recentering (ours), at the full budget and within 8,192 tokens.
$\Delta$Acc. indicates the accuracy difference between two rows that an arc spans in the table, in percentage points (green: gain, red: drop).
Bold: in each column, the best of a model's three rows.}
\label{tab:main}
\end{table*}

\subsection{Experimental Setup}
\label{sec:setup}

\paragraph{Training and evaluation.}
We trained four base models, i.e., Qwen3-1.7B, -4B and -8B \citep{DBLP:journals/corr/abs-2505-09388} and OLMo~3 7B Think \citep{DBLP:journals/corr/abs-2512-13961}, with LoRA adapters of rank 64 \citep{DBLP:conf/iclr/HuSWALWWC22} and, for Qwen3-4B and OLMo~3, also with all parameters.
The training uses the questions and reference solutions of OpenThoughts-Math-30K \citep{DBLP:conf/iclr/GuhaMKRSBNMVSSF26}, with 32 questions per update and each question used at most once.
Each student's results are averaged over two training runs with different random seeds.
The test set consists of 120 competition-math questions, 30 each from AIME 2024, 2025 and 2026\footnote{\url{https://maa.org/maa-invitational-competitions/}} and HMMT February 2025\footnote{\url{https://www.hmmt.org/www/archive/282}}.
All answers at test are generated with thinking enabled, at temperature 1.0, top-$p$ 0.95 and top-$k$ 20, with up to 38,912 tokens (the full budget).
An answer is deemed correct if it finishes within the pre-specified budget and its final answer matches the reference answer.
Unless stated otherwise, in evaluation, each model generates 24 answers per question, with three sampling seeds for a base model and two sampling seeds for each of the two training runs of a student.
Token-level loss clipping \citep{DBLP:journals/corr/abs-2601-18734} is a technique that can be used in training to alleviate performance degradation for OPSD students.
To compare with stronger baseline students, the full-budget accuracies in Tables~\ref{tab:main}, \ref{tab:mitigations}, and~\ref{tab:variants} use students trained with it, with the exception of OLMo~3 LoRA and Purified OPSD (Section~\ref{sec:mitigations}), as it degrades these students.
All other results in this paper use students trained without it by default.

\paragraph{Recentering.}
For the Qwen3-1.7B, -4B and -8B students, we use the one-pass estimate on one shared set of 256 prefixes.
Specifically, we generate two answers with the Qwen3-4B base model for each of 128 held-out questions of OpenThoughts-Math-30K, which are used neither in training nor in testing.
The window of answer tokens in Eq.~\ref{eq:delta} covers positions 32 to 255.
We set $L_{\max}$ to 32 for the 4B and 8B models (36 layers) and to 24 for the 1.7B model (28 layers).
These settings were fixed before the recentered students were evaluated on the test set.
We found that OLMo~3 (32 layers) is sensitive to the one-pass estimate, which leads to defective text.
We therefore use the layer-by-layer estimate for OLMo~3, on 32 prefixes pre-written by the OLMo~3 base model for a subset of the 128 held-out questions.
The window of answer tokens covers each whole answer, up to 16,384 tokens.
We tested $L_{\max} = 24$ and $28$ for OLMo~3, and Table~\ref{tab:main} reports 28 for the LoRA students and 24 for the students trained with all parameters.

\subsection{Reversing Performance Degradation}
\label{sec:main}

\begin{figure}[t]
  \centering
  \includegraphics[width=\columnwidth]{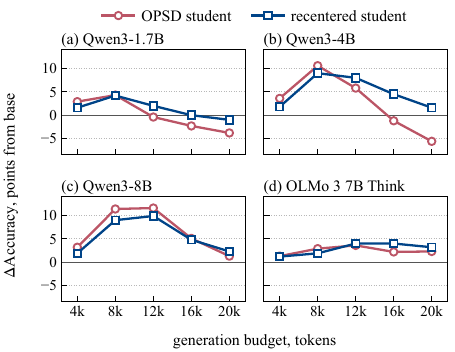}
  \caption{Accuracy within short generation budgets, from 4k (4,096) to 20k (20,480) tokens. The y-axis is the student's accuracy minus the base model's, in percentage points.}
  \label{fig:budget}
\end{figure}

Table~\ref{tab:main} reports the accuracy of the base models, their OPSD students and the recentered students at the full budget and within 8,192 tokens (the short budget).

\paragraph{Recentering recovers full-budget accuracy.}
In the full-budget panel, the OPSD students end $-4.7$ to $-0.8$ percentage points (\emph{points}) from their base models in five of the six settings; the exception is Qwen3-4B trained with all parameters ($+0.5$ points).
This degradation is in line with recent studies \citep{DBLP:journals/corr/abs-2609-39118,DBLP:journals/corr/abs-2609-20612,DBLP:journals/corr/abs-2607-05184}.
Recentering raises the accuracy of these five students by $+1.2$ to $+7.0$ points (2\% to 22\% relative to the OPSD students) and brings them back to or slightly above their base models ($+0.2$ to $+2.3$ points).
For the Qwen3-4B student trained with all parameters, it changes the accuracy little ($+0.3$ points).

\paragraph{Recentering maintains most short-budget gains.}
A strength of OPSD is its gain at short generation budgets \citep{DBLP:journals/corr/abs-2607-05184}.
Table~\ref{tab:main} shows that the OPSD students are above their base models in all six settings with short budget, by $+1.9$ to $+11.3$ points (14\% to 69\% relative).
Recentering retains 58\% to 95\% of this gain, so the recentered students stay $+1.1$ to $+9.0$ points (8\% to 55\% relative) above their base models.
Figure~\ref{fig:budget} extends this comparison to budgets from 4k to 20k tokens for the LoRA students.
From 4k to 12k tokens, the OPSD students show clear gains over their base models (except Qwen3-1.7B at 12k), and the recentered students stay close to them.
From 12k to 20k tokens, the gains of the OPSD students shrink or turn into losses, while the recentered students are clearly above the OPSD students in several cases, for example by $+5.7$ points for Qwen3-4B and by $+1.9$ points for OLMo~3 at 16k.

\subsection{Curbing Reference Hallucination and Suppressed Reconsideration}
\label{sec:behavior}

\begin{table}[t]
\centering
\small
\begin{tabular}{@{}l c@{}l@{}c@{}l@{}c@{}l@{}}
\toprule
Model & \makebox[0pt]{Base} & & \makebox[0pt]{OPSD student} & & \makebox[0pt]{+ Recentering} & \makebox[17.5pt]{} \\
\midrule
\multicolumn{7}{@{}l@{}}{\emph{Mentions of a reference solution (\%)}} \\
Qwen3-1.7B & \phantom{0}0.0 & \begin{picture}(44,0)\put(2,0.6){\color{dropred}\vector(1,0){40}}\put(22,2.0){\makebox(0,0)[b]{\ddrop{+90.8}}}\end{picture} & 90.8 & \begin{picture}(44,0)\put(2,0.6){\color{gaingreen}\vector(1,0){40}}\put(22,2.0){\makebox(0,0)[b]{\dgain{-67.9}}}\end{picture} & 22.9 & \\
Qwen3-4B & \phantom{0}0.0 & \begin{picture}(44,0)\put(2,0.6){\color{dropred}\vector(1,0){40}}\put(22,2.0){\makebox(0,0)[b]{\ddrop{+92.5}}}\end{picture} & 92.5 & \begin{picture}(44,0)\put(2,0.6){\color{gaingreen}\vector(1,0){40}}\put(22,2.0){\makebox(0,0)[b]{\dgain{-51.7}}}\end{picture} & 40.8 & \\
Qwen3-8B & \phantom{0}0.0 & \begin{picture}(44,0)\put(2,0.6){\color{dropred}\vector(1,0){40}}\put(22,2.0){\makebox(0,0)[b]{\ddrop{+91.7}}}\end{picture} & 91.7 & \begin{picture}(44,0)\put(2,0.6){\color{gaingreen}\vector(1,0){40}}\put(22,2.0){\makebox(0,0)[b]{\dgain{-62.1}}}\end{picture} & 29.6 & \\
\addlinespace
\multicolumn{7}{@{}l@{}}{\emph{Deference to a reference solution (\%)}} \\
Qwen3-1.7B & \phantom{0}0.0 & \begin{picture}(44,0)\put(2,0.6){\color{dropred}\vector(1,0){40}}\put(22,2.0){\makebox(0,0)[b]{\ddrop{+79.2}}}\end{picture} & 79.2 & \begin{picture}(44,0)\put(2,0.6){\color{gaingreen}\vector(1,0){40}}\put(22,2.0){\makebox(0,0)[b]{\dgain{-60.9}}}\end{picture} & 18.3 & \\
Qwen3-4B & \phantom{0}0.0 & \begin{picture}(44,0)\put(2,0.6){\color{dropred}\vector(1,0){40}}\put(22,2.0){\makebox(0,0)[b]{\ddrop{+73.8}}}\end{picture} & 73.8 & \begin{picture}(44,0)\put(2,0.6){\color{gaingreen}\vector(1,0){40}}\put(22,2.0){\makebox(0,0)[b]{\dgain{-48.4}}}\end{picture} & 25.4 & \\
Qwen3-8B & \phantom{0}0.0 & \begin{picture}(44,0)\put(2,0.6){\color{dropred}\vector(1,0){40}}\put(22,2.0){\makebox(0,0)[b]{\ddrop{+60.0}}}\end{picture} & 60.0 & \begin{picture}(44,0)\put(2,0.6){\color{gaingreen}\vector(1,0){40}}\put(22,2.0){\makebox(0,0)[b]{\dgain{-46.7}}}\end{picture} & 13.3 & \\
\addlinespace
\multicolumn{7}{@{}l@{}}{\emph{Verification words per answer}} \\
Qwen3-1.7B & 22.2 & \begin{picture}(44,0)\put(2,0.6){\color{dropred}\vector(1,0){40}}\put(22,2.0){\makebox(0,0)[b]{\ddrop{-8.9}}}\end{picture} & 13.3 & \begin{picture}(44,0)\put(2,0.6){\color{gaingreen}\vector(1,0){40}}\put(22,2.0){\makebox(0,0)[b]{\dgain{+5.6}}}\end{picture} & 18.9 & \\
Qwen3-4B & 26.1 & \begin{picture}(44,0)\put(2,0.6){\color{dropred}\vector(1,0){40}}\put(22,2.0){\makebox(0,0)[b]{\ddrop{-12.6}}}\end{picture} & 13.5 & \begin{picture}(44,0)\put(2,0.6){\color{gaingreen}\vector(1,0){40}}\put(22,2.0){\makebox(0,0)[b]{\dgain{+4.4}}}\end{picture} & 17.9 & \\
Qwen3-8B & 28.4 & \begin{picture}(44,0)\put(2,0.6){\color{dropred}\vector(1,0){40}}\put(22,2.0){\makebox(0,0)[b]{\ddrop{-11.8}}}\end{picture} & 16.6 & \begin{picture}(44,0)\put(2,0.6){\color{gaingreen}\vector(1,0){40}}\put(22,2.0){\makebox(0,0)[b]{\dgain{+6.8}}}\end{picture} & 23.4 & \\
\addlinespace
\multicolumn{7}{@{}l@{}}{\emph{Verification words per 1,000 tokens}} \\
Qwen3-1.7B & 1.42 & \begin{picture}(44,0)\put(2,0.6){\color{dropred}\vector(1,0){40}}\put(22,2.0){\makebox(0,0)[b]{\ddrop{-0.26}}}\end{picture} & 1.16 & \begin{picture}(44,0)\put(2,0.6){\color{gaingreen}\vector(1,0){40}}\put(22,2.0){\makebox(0,0)[b]{\dgain{+0.12}}}\end{picture} & 1.28 & \\
Qwen3-4B & 1.76 & \begin{picture}(44,0)\put(2,0.6){\color{dropred}\vector(1,0){40}}\put(22,2.0){\makebox(0,0)[b]{\ddrop{-0.57}}}\end{picture} & 1.19 & \begin{picture}(44,0)\put(2,0.6){\color{gaingreen}\vector(1,0){40}}\put(22,2.0){\makebox(0,0)[b]{\dgain{+0.18}}}\end{picture} & 1.37 & \\
Qwen3-8B & 1.89 & \begin{picture}(44,0)\put(2,0.6){\color{dropred}\vector(1,0){40}}\put(22,2.0){\makebox(0,0)[b]{\ddrop{-0.44}}}\end{picture} & 1.45 & \begin{picture}(44,0)\put(2,0.6){\color{gaingreen}\vector(1,0){40}}\put(22,2.0){\makebox(0,0)[b]{\dgain{+0.27}}}\end{picture} & 1.72 & \\
\bottomrule
\end{tabular}
\caption{Reference hallucination (mentions and deference) and suppressed reconsideration (verification words) issues of the Qwen3 LoRA students. Each arrow carries the change from left to right, in percentage points for mentions and deference (red: away from the base model; green: back toward it).}
\label{tab:behavior}
\end{table}

Table~\ref{tab:behavior} reports the issues of reference hallucination and suppressed reconsideration in OPSD trained Qwen3 students and shows the effectiveness of our recentering method.

\paragraph{Recentering removes most of the reference hallucination.}
As shown in Table~\ref{tab:behavior}, more than 90\% of the OPSD students' answers \emph{mention} a hallucinated reference solution, and 60.0\% to 79.2\% \emph{defer} to it, i.e., take its values or claims as true.
Mentions and deference are judged by GPT-6.1 Sol\footnote{\url{https://openai.com/index/introducing-gpt-6-1-sol/}} on 240 answers per model.
Furthermore, to verify the judgment, one of the authors manually labeled a stratified random sample of 100 judged answers without knowing the model or the judge's labels.
GPT-6.1 Sol agrees with these labels on 94\% of the answers.
Recentering reduces OPSD students' hallucination mentions by 51.7 to 67.9 percentage points (56\% to 75\% relatively) and reduces their deference by 46.7 to 60.9 points (66\% to 78\% relatively).

\paragraph{Recentering restores part of the lost verification.}
The OPSD students also exhibit suppressed reconsideration \citep{DBLP:journals/corr/abs-2607-05184,DBLP:journals/corr/abs-2609-20612}: they use 8.9 to 12.6 fewer \emph{verification words} per answer than their base models, and fewer per 1,000 tokens as well.
We count a set of phrases such as ``verify'' and ``double-check'', extending the examples of \citet{DBLP:journals/corr/abs-2607-05184}.
Recentering adds $+4.4$ to $+6.8$ verification words per answer (35\% to 63\% of the OPSD students' lost).

\subsection{Comparison with Training-based Methods}
\label{sec:mitigations}

\begin{table}[t]
\centering
\small
\begin{tabular}{lll}
\toprule
Qwen3-4B & Full budget & Short budget \\
\midrule
Base & 62.0 & 17.5 \\
OPSD student & 59.1\,\ddrop{-2.9} & 28.1\,\dgain{+10.6} \\
+ Recentering (ours) & \textbf{63.1}\,\dgain{+1.1} & \underline{26.5}\,\dgain{+9.0} \\
\addlinespace
\rowcolor{gray!15} Purified OPSD & \underline{62.8}\,\dgain{+0.8} & 15.3\,\ddrop{-2.2} \\
\rowcolor{gray!15} Answer-only OPSD & 62.7\,\dgain{+0.7} & 24.8\,\dgain{+7.3} \\
\rowcolor{gray!15} AD-OPSD & 61.9\,\ddrop{-0.1} & \textbf{27.0}\,\dgain{+9.5} \\
\bottomrule
\end{tabular}
\caption{Recentering and other mitigation methods on the Qwen3-4B LoRA students, in accuracy (\%) with $\Delta$Acc. from the base model. Training-based methods are shaded. Bold and underline mark the best and the second-best method per column.}
\label{tab:mitigations}
\end{table}

To further assess the effectiveness of recentering, we compare it in Table~\ref{tab:mitigations} with recent variants of OPSD that address these issues during training.
Answer-only OPSD follows the final-answer-only condition of \citet{DBLP:journals/corr/abs-2607-05184}, in which the teacher is provided with the final answer instead of the full reference solution.
Purified OPSD \citep{DBLP:journals/corr/abs-2607-02234} removes from the teacher's signal the part that corresponds to the reference solution alone.
AD-OPSD \citep{DBLP:journals/corr/abs-2607-10805} adaptively mixes the teacher's distribution with that of the base model on the tokens where the student is most uncertain.

As shown in Table~\ref{tab:mitigations}, recentering is competitive with these methods without any new training.
The recentered students end $+1.1$ and $+9.0$ percentage points from the base model at the two budgets, compared with $+0.7$ and $+7.3$ points for Answer-only OPSD and $-0.1$ and $+9.5$ points for AD-OPSD.
Purified OPSD keeps the full-budget accuracy ($+0.8$ points), but it loses the short-budget gain ($-2.2$ points).

\subsection{Properties of the Activation Offset}
\label{sec:offset-props}

\begin{figure}[t]
  \centering
  \includegraphics[width=\columnwidth]{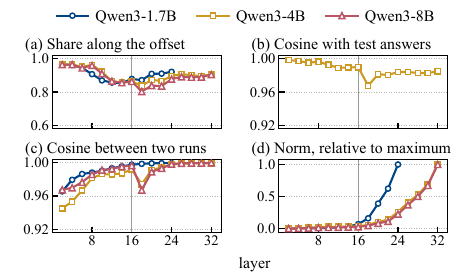}
  \caption{Properties of the activation offset across layers. (a) Mean share of $\|\delta_{L}(x)\|^{2}$ (Eq.~\ref{eq:delta}) that lies along $o_{L}$ (Eq.~\ref{eq:offset}). (b) Cosine between $o_{L}$ and the offset measured on test answers. (c) Cosine between the offsets of two training runs. (d) Norm of $o_{L}$ relative to its maximum. The vertical line marks layer 16.}
  \label{fig:offset-layers}
\end{figure}

Figure~\ref{fig:offset-layers} shows three properties of the activation offset.

\paragraph{The offset is shared across inputs.}
The differences $\delta_{L}(x)$ of the individual prefixes point nearly the same way as their mean $o_{L}$.
As shown in Figure~\ref{fig:offset-layers}(a), on average at least 0.80 of $\|\delta_{L}(x)\|^{2}$ lies along $o_{L}$ in layers 16 and above.
In these layers, at least 98.4\% of the prefixes also have a positive projection on $o_{L}$.
Also, as shown in Figure~\ref{fig:offset-layers}(b) for Qwen3-4B, the offset measured instead on answers to the test questions has a cosine of at least 0.967 with $o_{L}$ at every edited layer.

\paragraph{The offset is reproducible across training runs.}
As shown in Figure~\ref{fig:offset-layers}(c), the cosine between the offsets of two training runs is at least 0.967 in layers 16 and above.

\paragraph{The offset grows with depth.}
As shown in Figure~\ref{fig:offset-layers}(d), the norm of the offset is small in the lower layers and grows up to the top edited layer.
At layer 16, it is still below 8\% of its value there, so most of the offset arises in the upper layers.

Note that all three properties also hold for the students trained with all parameters and the OLMo~3 LoRA students trained with loss clipping.
In layers 16 and above, at least 99.2\% of their prefixes have a positive projection on $o_{L}$, with a share of at least 0.80 and a cosine of at least 0.960 between two training runs.
The norm of their offsets at layer 16 is at most 35\% of its value at the top edited layer.

\subsection{Measuring and Subtracting the Offset}
\label{sec:offset-compute}

\begin{table}[t]
\centering
\small
\begin{tabular}{@{}lccc@{}}
\toprule
Qwen3-4B & Full & Short & Mentions \\
\midrule
OPSD student & 59.1 & 28.1 & 92.5 \\
+ Recentering (ours) & 63.1 & 26.5 & 40.8 \\
\addlinespace
Random directions & 59.6 & 27.8 & 90.8 \\
$1.5\times$ the offset & 60.1 & 23.3 & 12.5 \\
Also layers 34 and 36 & 60.2 & 25.6 & 5.8 \\
Layer-by-layer estimate & 63.0 & 26.2 & 60.8 \\
\bottomrule
\end{tabular}
\caption{Variants of recentering, in accuracy (\%) at the full and the short budget and in the share of answers that mention a reference solution (\%). The short-budget accuracy of the stronger edit is averaged over 16 answers per question instead of 24.}
\label{tab:variants}
\end{table}

Table~\ref{tab:variants} compares major variants of our method.

\paragraph{Random directions change neither accuracy nor mentions.}
When random directions of the same norm are subtracted instead of the offset, the accuracy at both budgets and the share of mentions stay close to those of the OPSD student.

\paragraph{Stronger or wider edits cost accuracy.}
Subtracting 1.5 times the offset or also editing layers 34 and 36 leaves mentions in only 12.5\% and 5.8\% of the answers.
However, both variants lower the full-budget accuracy by about 3 percentage points, and the stronger edit also lowers the short-budget accuracy.

\paragraph{The one-pass estimate fails only on OLMo~3.}
For Qwen3-4B, the layer-by-layer estimate brings no gain over the one-pass estimate.
It reaches 63.0\% and 26.2\% at the two budgets against 63.1\% and 26.5\%, and it leaves more mentions (60.8\% against 40.8\%).
For the OLMo~3 LoRA students trained with loss clipping, however, the one-pass estimate produces a visible defect in most answers, such as broken characters or an unfinished sentence, which the layer-by-layer estimate largely avoids.
\section{Conclusion}
\label{sec:conclusion}

In this paper, we found that OPSD students of thinking models, trained with thinking enabled, differ from their base models by an approximately consistent activation offset, which is one mean vector per layer that nearly every prefix shares.
Removing this offset mitigates performance degradation, reference hallucination, and suppressed reconsideration.
Our recentering method measures the offset with forward passes over a small set of prefixes and subtracts it at inference, without training.
On Qwen3 (1.7B, 4B, 8B) and OLMo~3 (7B), our method effectively recovers the accuracy that OPSD loses at the full budget and retains 58\% to 95\% of OPSD's gain at the short budget.
On Qwen3, it reduces reference hallucination by 56\% to 75\% and restores 35\% to 63\% of the suppressed reconsideration.

\section*{Limitations}
Our work has three main limitations.
First, our evidence comes from mathematical questions in English with verifiable answers.
Recentering itself does not need answer verification or labels, but its benefits on other tasks, particularly those with unstructured or hard-to-verify answers and those in other domains or languages, remain to be tested.
Second, recentering effectively recovers the accuracy that the OPSD students lose at the full budget, but it reduces the behavioral issues without fully removing them.
The recentered students still show more reference hallucination and less reconsideration than their base models.
Third, recentering requires access to the residual streams of the student and its base model.
This access may not be available for closed-source models.

\section*{Acknowledgments}

This work was partially funded by the AI Tumor Board: Personalized Decision Support Project in Precision Oncology funded by The LOOP Zurich, and the SNSF MetaboLinkAI project, grant: 10.002.786.

\bibliography{bib/custom}




\end{document}